\documentclass[letterpaper]{article}
\usepackage{aaai2027}
\usepackage[hyphens]{url}
\usepackage{graphicx}
\usepackage{natbib}
\usepackage{caption}

\usepackage{booktabs}
\usepackage{multirow}
\usepackage{amsmath}
\usepackage{amssymb}

\title{SimpleAD: Exploring Temporal Modeling in Scene-Centric End-to-End Autonomous Driving}

\author{
  Xiaoyu Li\textsuperscript{\rm 1,2},
  Jiajia Fu\textsuperscript{\rm 1}\equalcontrib,
  Xian Wu\textsuperscript{\rm 1}\equalcontrib,
  Jianyun Xu\textsuperscript{\rm 2},
  Chunyong Hu\textsuperscript{\rm 2},\\
  Ruihang Li\textsuperscript{\rm 2},
  Zhiqiang Jiang\textsuperscript{\rm 1},
  Sheng Yang\textsuperscript{\rm 2}\protect\thanks{Corresponding authors: Lijun Zhao and Sheng Yang.},
  Lijun Zhao\textsuperscript{\rm 1}\protect\footnotemark[2],
  Lining Sun\textsuperscript{\rm 1}
}

\affiliations{
  \textsuperscript{\rm 1}Harbin Institute of Technology, Harbin, China\\
  \textsuperscript{\rm 2}Unmanned Vehicle Dept., CaiNiao Inc., Alibaba Group, Hangzhou, China
}

\begin{document}

\maketitle

\begin{abstract}
Temporal modeling is fundamental to end-to-end autonomous driving (E2EAD), enabling the reuse of historical context for consistent planning.
Existing methods typically incorporate temporal context through bird's-eye-view (BEV) features or task-specific instance queries.
In this paper, we present SimpleAD, a scene-centric and perception-free E2EAD framework that integrates latent scene prediction into a temporal driving policy.
SimpleAD encodes the environment into sparse scene tokens with global context, from which a lightweight planning decoder directly predicts future waypoints.
This compact design dispenses with explicit perception supervision, reducing annotation costs and inference latency while mitigating cascaded perception errors.
For temporal modeling, SimpleAD formulates scene propagation as a predict--update estimation process.
An action-conditioned transformer-based scene predictor serves as a latent world model, producing task-relevant priors that directly inform planning at subsequent time steps.
A cross-attention temporal encoder then updates these priors with current observations, yielding posterior scene representations for planning and further propagation.
Trained solely with camera inputs and expert trajectory supervision, SimpleAD achieves 86.7 PDMS at 86.2 FPS on the large-scale NAVSIM benchmark with a ResNet-34 backbone, demonstrating a favorable balance between planning accuracy and computational efficiency.
With a stronger self-supervised backbone, SimpleAD achieves state-of-the-art performance among perception-free methods, outperforming many perception-supervised approaches.
On the photorealistic closed-loop benchmark, SimpleAD also matches or surpasses current leading baselines.
\end{abstract}

\begin{links}
  \noindent\link{Code}{https://github.com/lixiaoyu2000/Simple-AD}
\end{links}

\section{Introduction}
\label{sec:intro}

\begin{figure}[t]
  \centering
  \includegraphics[width=0.99\columnwidth]{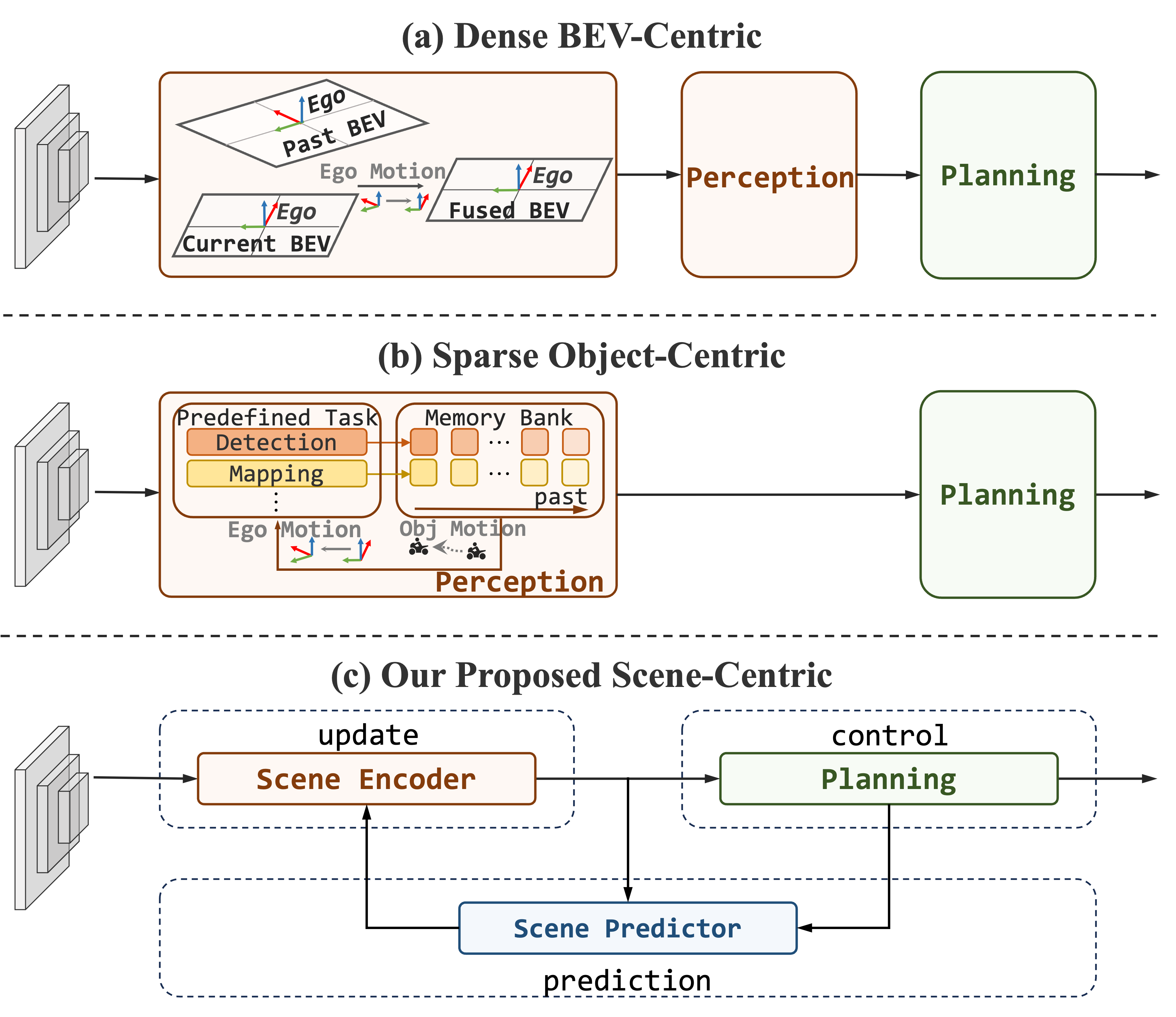}
  \caption{Temporal modeling strategies in E2EAD.}
  \label{fig:tease}
\end{figure}

End-to-end autonomous driving (E2EAD) aims to jointly optimize perception and planning within a fully differentiable framework.
This paradigm encourages planning-oriented scene representation and tighter coupling between scene understanding and decision-making.
Temporal modeling plays a crucial role in E2EAD by propagating historical information to improve current-frame reasoning and downstream planning.
As illustrated in Fig.~\ref{fig:tease}, dense BEV features and sparse instance queries are the two dominant carriers for propagating temporal information.

BEV-centric approaches~\cite{jiang2023vad, bevplanner} transmit temporal cues through structured BEV representations.
They typically cache historical BEV feature maps, align them to the current frame using ego poses to reduce spatio-temporal discrepancies, and fuse them with current features via temporal attention~\cite{li2024bevformer} or feature concatenation.
The fused representation is then consumed by perception and planning heads for scene interpretation and decision-making.
Although effective, these approaches incur substantial computational costs from 2D-to-3D transformations and dense feature fusion.

Query-centric methods~\cite{sun2025sparsedrive, jia2025drivetransformer} reduce reliance on dense BEV features.
Representative methods structure the environment with intermediate perception tasks, such as detection~\cite{wang2023exploring}, tracking~\cite{ding2024ada}, and mapping~\cite{yuan2024streammapnet}.
They maintain a first-in-first-out (FIFO) memory bank of task-specific queries and compensate historical queries with object and ego motion to improve inter-frame correspondence before temporal aggregation.
Current queries then attend to the memory bank to retrieve temporal cues efficiently.
Although computationally lightweight, these methods are constrained by task-specific queries and limited cross-task information exchange, hindering holistic scene representation.

In contrast, we propose SimpleAD, a scene-centric and perception-free E2EAD framework with an implicit temporal estimation mechanism.
SimpleAD represents the environment using sparse scene tokens with rich global context, from which a lightweight planning decoder directly predicts future waypoints.
This scene-centric design combines computational efficiency with holistic scene understanding, while the removal of explicit perception heads and their supervision reduces annotation costs, inference latency, and error propagation from intermediate perception tasks.
To further enrich scene representations, SimpleAD models temporal dynamics by formulating scene propagation as a predict--update estimation process.
\textbf{Predict.} Inspired by world-model-based E2EAD methods~\cite{zhang2025seerdrive, yang2026worldrft}, SimpleAD employs an action-conditioned transformer to predict future scene tokens from current representations.
Trained solely through trajectory imitation, the predictor produces task-relevant priors that inform planning at subsequent time steps.
Existing methods use scene prediction for auxiliary feature supervision~\cite{li2025enhancing, li2025ssr}, trajectory evaluation~\cite{zheng2025world4drive}, or refinement of current plan~\cite{zhang2026resworld}.
Direct temporal aggregation must nevertheless account for discrepancies between historical representations and the evolving scene state~\cite{li2026HAT}.
Meanwhile, explicit geometric alignment through 3D warping typically relies on structured spatial layouts and is therefore difficult to apply directly to abstract scene tokens.
SimpleAD addresses this challenge through predictor-guided temporal propagation.
The predictor learns action-conditioned latent transitions without requiring structured perception or hand-crafted geometric transformations.
After each planning step, its predictions are carried into the next observation step for correction and reuse in planning and further propagation.
\textbf{Update.}
A cross-attention temporal encoder then acts as a posterior corrector, integrating the predicted priors with current observations to produce refined scene representations.
The updated representations are used for planning, while the posterior scene tokens and predicted waypoints condition scene prediction at the next time step.
Through this predict–update framework, SimpleAD maintains a compact recurrent scene representation for planning.

Trained solely on camera inputs under expert trajectory supervision, SimpleAD achieves compelling performance on the large-scale NAVSIM benchmark.
Equipped with a lightweight ResNet-34 backbone, it yields 86.7 PDMS at 86.2 FPS, striking an appealing balance between planning accuracy and computational efficiency.
Integrating a stronger self-supervised backbone~\cite{wang2026drivejepa} further boosts performance, setting a new SOTA among perception-free methods and outperforming several perception-based counterparts.
Furthermore, SimpleAD demonstrates strong zero-shot generalization on the photorealistic closed-loop HUGSIM, on par with or surpassing advanced baselines.
These results underscore the efficacy and promise of scene-centric, perception-free modeling for efficient and accurate E2EAD.
Our main contributions are:

\begin{itemize}
  \item We propose SimpleAD, a scene-centric and perception-free E2EAD framework that advances temporal modeling for holistic scene representation.

  \item We formulate scene-centric temporal modeling as a predict–update estimation process, where action-conditioned world modeling propagates task-relevant priors and current observations refine them into posterior scene representations for planning.

  \item Using only planning imitation loss, SimpleAD establishes SOTA performance among perception-free methods on NAVSIM and demonstrates strong zero-shot generalization on the photorealistic closed-loop HUGSIM.
\end{itemize}

\section{Related Work}

\paragraph{E2EAD} integrates scene understanding and decision-making within a differentiable pipeline.
Existing methods mainly use dense BEV features~\cite{jiang2023vad, guo2025end} or sparse query representations~\cite{sun2025sparsedrive, song2025don} for scene modeling.
Intermediate tasks~\cite{wang2023exploring, liaomaptr} are commonly introduced to enforce explicit perceptual structure.
Given the scene context, planning decoders predict the ego trajectory.
Early methods~\cite{jiang2023vad, hu2023planning} use deterministic decoders to imitate expert trajectories, while recent approaches adopt probabilistic decoders, such as vocabulary-based prediction~\cite{jiang2026vadv2}, flow matching~\cite{xing2025goalflow}, and diffusion models~\cite{liao2025diffusiondrive}.
Several methods further integrate a powerful scorer to imitate a driving-quality oracle and select the best trajectory through one-shot~\cite{guo2025ipad} or iterative~\cite{yao2026drivesuprim} selection.
SimpleAD improves scene representations through sparse scene tokens and temporal modeling, complementing planner-side designs for trajectory generation and selection.
Recently, world modeling has shown promise for E2EAD reasoning.
Perception-based methods use world models for action reasoning~\cite{shang2026dynvla} or trajectory evaluation~\cite{li2025wote}.
Scene-centric methods use latent scene prediction for representation learning and planning~\cite{zheng2025world4drive, yang2026worldrft, li2025enhancing}, with some incorporating visual foundation models to strengthen scene representations.
WorldRFT~\cite{yang2026worldrft} and SSR~\cite{li2025ssr} use future-feature prediction as auxiliary supervision, whereas World4Drive~\cite{zheng2025world4drive} and ResWorld~\cite{zhang2026resworld} use predicted future for trajectory selection and refinement, respectively.
SimpleAD uses predicted scene tokens as task-relevant priors, updates them with new observations, and reuses the resulting scene representations for planning and further propagation.

\paragraph{State Estimation in E2EAD.}
Perception-based E2EAD methods typically estimate structured object states through temporal fusion.
A canonical implementation consists of four components:
(1) a memory bank that stores historical instance states,
(2) a prior estimator that propagates states across frames,
(3) an observer that extracts current-frame measurements, and
(4) a posterior corrector that fuses priors with observations to update perception results.
These methods usually rely on BEV grids~\cite{li2024bevformer, huang2022bevdet4d} or instance queries~\cite{wang2023exploring, sun2025sparsedrive}.
State propagation is often driven by explicit motion priors~\cite{li2026HAT, lin2023sparse4d}, followed by task-specific cross-frame decoders for temporal refinement~\cite{tang2025hip}.
Despite their effectiveness, such pipelines require costly annotations and introduce considerable computational overhead.
Perception-free approaches estimate scene states in latent feature space without explicit perception supervision.
Representative methods learn temporal dynamics through latent reconstruction~\cite{li2025enhancing, wang2026latent} or aggregate past observations via temporal attention~\cite{zheng2025world4drive, zhang2025epona}.
Future-feature supervision alone does not require predicted states to be reused for inference-time updates, while direct past fusion leaves inter-frame scene changes to corrector.
SimpleAD predicts task-relevant scene priors conditioned on actions and refines them with current observations, supporting holistic scene understanding and consistent planning.

\section{Method}

\begin{figure*}[t]
  \centering
  \includegraphics[width=0.95\textwidth]{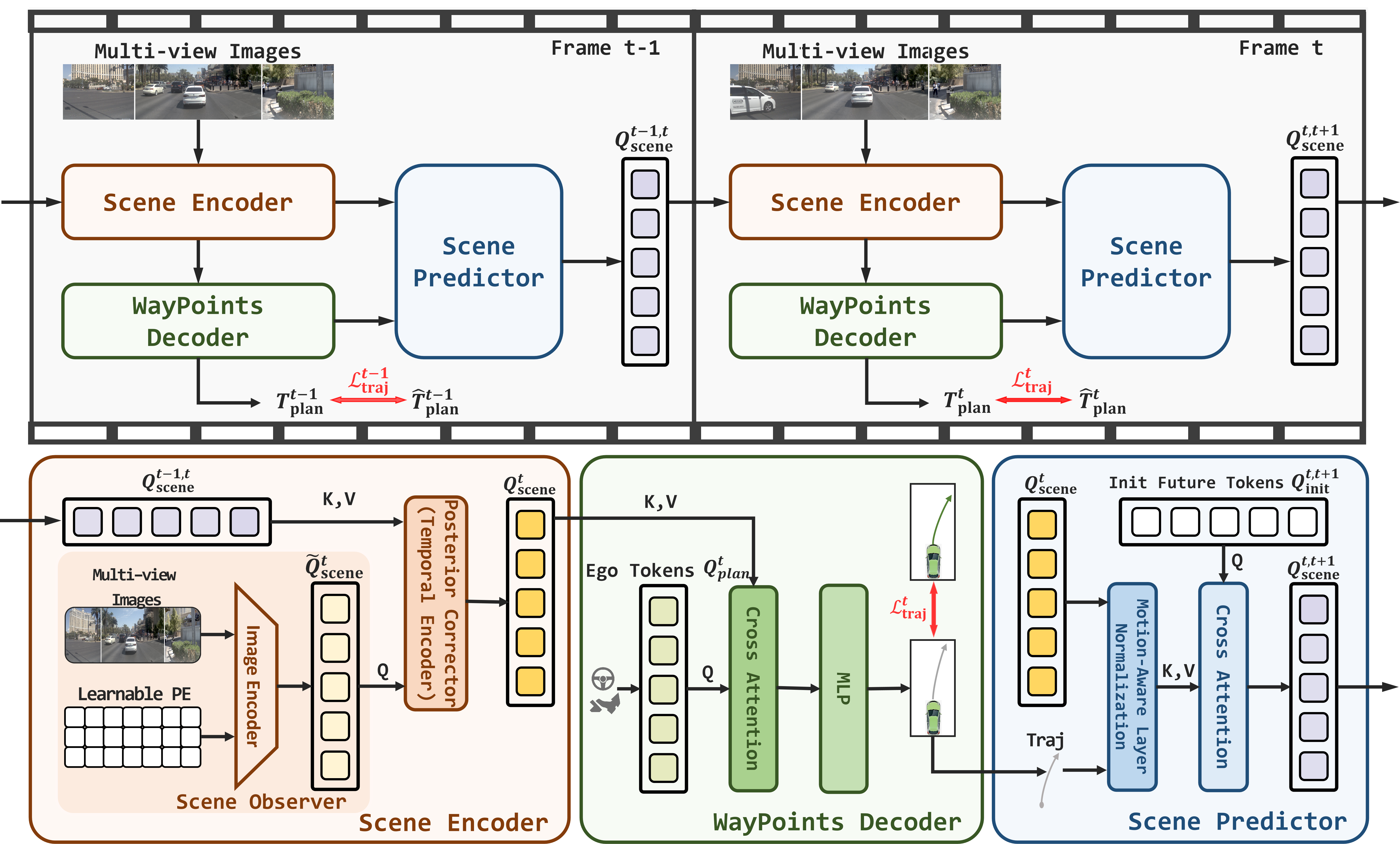}
  \caption{\textcolor{black}{Overview of our proposed method. }}
  \label{fig:framework}
\end{figure*}

Fig.~\ref{fig:framework} illustrates the architecture of SimpleAD.
The methodology comprises two components.
Sec.~\ref{single_frame_simplead} introduces our scene-centric, single-frame, perception-free E2EAD design.
Sec.~\ref{multi_frame_simplead} extends the vanilla approach to a multi-frame system, demonstrating how SimpleAD achieves coherent temporal modeling through a predict–update paradigm.

\subsection{Vanilla SimpleAD}
\label{single_frame_simplead}
In this section, we introduce vanilla SimpleAD, a minimal E2EAD pipeline that is perception-free and relies exclusively on the current frame for imitation planning.

\paragraph{Scene Encoder.}
Given the surrounding $N$-view images $\mathcal{I}^{t}$ at frame $t$, the image encoder extracts the multi-image features $F^{t}_{\text{cam}}
\in \mathbb{R}^{N \times H \times W \times C_{\text{cam}}}$, where $H$, $W$, and $C_\text{cam}$ denote the spatial height, width, and channel dimension of the features, respectively.
Previous E2EAD methods enhance scene representation by applying BEV feature~\cite{prakash2021multi} or sparse task-specific query~\cite{sun2025sparsedrive} to $F^{t}_{\text{cam}}$.
While effective, these representations are often coupled with structured perception objectives and task-specific supervision.
Instead, SimpleAD uses a pretrained visual backbone to construct scene representations without task-specific perception structure, drawing on semantic and geometric priors of the model.
Specifically, $F^{t}_{\text{cam}}$ is flattened and projected through a multi-layer perceptron (MLP).
Learnable positional embeddings (PE) are then added to obtain scene observations $\tilde{Q}^{t}_{\text{scene}} \in \mathbb{R}^{N_{\text{scene}} \times C}$, where $N_{\text{scene}}$ is $N \times H \times W$.
The process is formulated as:
\begin{equation}
  \begin{aligned}
    F^{t}_{\text{cam}} &= \mathrm{ImageEncoder}(\mathcal{I}^{t}),\\
    \tilde{Q}^{t}_{\text{scene}} &= \mathrm{MLP}(\mathrm{Flatten}(F^{t}_{\text{cam}})) + \mathrm{PE}.
  \end{aligned}
  \label{eq:scene_encoder1}
\end{equation}

\paragraph{Waypoints Decoder.}
Following prior works~\cite{li2025ssr}, we initialize a set of learnable planning queries $Q^{t}_{\text{plan}} \in \mathbb{R}^{N_{\text{pose}} \times C}$, where $N_{\text{pose}}$ is the waypoints number.
The planning queries interact with $\tilde{Q}^{t}_{\text{scene}}$ through cross-attention~\cite{vaswani2017attention}, producing scene-aware planning representations.
An MLP then predicts the trajectory $T^{t}_{\text{plan}} \in \mathbb{R}^{N_{\text{pose}} \times 3}$.
Each waypoint consists of a 2D position and heading angle.
The decoding process is formulated as:
\begin{equation}
  \begin{aligned}
    Q^{t}_{\text{plan}} &= \mathrm{CrossAttn}(Q=Q^{t}_{\text{plan}}, K,V=\tilde{Q}^{t}_{\text{scene}}),\\
    T^{t}_{\text{plan}} &= \mathrm{MLP}(Q^{t}_{\text{plan}}).
  \end{aligned}
  \label{eq:waypoint_decoder}
\end{equation}

\paragraph{Training.}
The single-frame SimpleAD is trained using a trajectory imitation loss $\mathcal{L}^{t}_{\text{traj}}$, defined as the L1 distance between $T^{t}_{\text{plan}}$ and the expert trajectory $\hat{T}^{t}_{\text{plan}}$.

\subsection{Streaming SimpleAD}
\label{multi_frame_simplead}
This section presents the scene-centric temporal modeling framework of SimpleAD.
It extends the vanilla architecture with a scene predictor that propagates historical scene tokens as temporal priors and a posterior corrector that integrates these priors with current observations.

\paragraph{Memory Bank.}
The trajectory $T^{t-1}_{\text{plan}}$ and posterior scene tokens $Q^{t-1}_{\text{scene}}$ from the last frame $t-1$ are cached.
For the first frame, we use a set of learnable tokens as the scene prior.

\paragraph{Scene Predictor.}
Scene evolution introduces discrepancies between historical observations and the current state, motivating the use of predicted scene tokens as more effective planning priors, as shown in Table~\ref{tab:past_token_source}.
However, explicit geometric alignment is difficult to apply directly to abstract scene tokens.
SimpleAD therefore employs an action-conditioned transformer as a latent world model to learn deterministic scene transitions and produce task-relevant priors for subsequent observation updates and planning.
We further observe that the reconstruction supervision adopted in existing world-model paradigms can negatively affect temporal modeling.
The latent-world scene prediction function $f(\cdot)$ is defined as:
\begin{equation}
  \begin{aligned}
    Q^{t-1, t}_{\text{scene}} &= f(Q^{t-1}_{\text{scene}}, T^{t-1}_{\text{plan}}),
  \end{aligned}
  \label{eq:wm}
\end{equation}
where $Q^{t-1, t}_{\text{scene}} \in \mathbb{R}^{N_{\text{scene}} \times C}$ denotes the predicted scene prior.

The world transition proceeds in two stages.
First, given the past predicted trajectory $T^{t-1}_{\text{plan}}$ as the control input and the previous scene tokens $Q^{t-1}_{\text{scene}}$ as the state, the predictor constructs action-conditioned tokens $Q^{t-1}_{\text{action}} \in \mathbb{R}^{N_{\text{scene}} \times C}$.
Specifically, a lightweight Motion-Aware Layer Normalization (MLN)~\cite{wang2023exploring} injects action information into scene tokens by conditioning the normalization on $T^{t-1}_{\text{plan}}$.
The trajectory is flattened and broadcast to each scene token $\mathbf{q} \in Q^{t-1}_{\text{scene}}$ as an action code $\mathbf{a}$.
For each token, MLN computes $\gamma(\mathbf{a}) \odot \mathrm{LN}(\mathbf{q}) + \beta(\mathbf{a})$, where $\gamma(\cdot)$ and $\beta(\cdot)$ are lightweight MLPs that map the action code to modulation parameters.
Additionally, the prediction interval $\Delta t$ is encoded by an MLP and embedded in action-conditioned tokens to explicitly distinguish controls.
Subsequently, a set of learnable future tokens $Q^{t-1, t}_{\text{init}}$ is initialized.
These tokens interact with the action-conditioned tokens through multi-layer cross-attention to generate the scene prior $Q^{t-1,t}_{\text{scene}}$:
\begin{equation}
  \begin{aligned}
    Q^{t-1}_{\text{action}} &= \mathrm{MLN}(Q^{t-1}_{\text{scene}}, T^{t-1}_{\text{plan}}) + \mathrm{MLP}(\Delta t),\\
    Q^{t-1, t}_{\text{scene}} &= \mathrm{CrossAttn}(Q=Q^{t-1, t}_{\text{init}}, K,V=Q^{t-1}_{\text{action}}).
  \end{aligned}
  \label{eq:scene_predictor}
\end{equation}

\label{re_loss_pro}
Existing world-model-based E2EAD methods~\cite{li2025enhancing, li2025ssr, yang2026worldrft} typically supervise predicted tokens with next-frame observations using an MSE reconstruction loss.
Specifically, the predicted prior $Q^{t-1,t}_{\text{scene}}$ is constrained to regress the gradient-detached observation token $\tilde{Q}^{t}_{\text{scene}}$, i.e., $\mathcal{L}_{\mathrm{rec}} = \mathrm{MSE}(Q^{t-1,t}_{\mathrm{scene}}, \mathrm{stopgrad}(\tilde{Q}^{t}_{\text{scene}}))$.
Table~\ref{tab:past_token_source} shows that reconstruction supervision degrades planning when predicted tokens serve as temporal priors.
Our analysis shows that these priors become more redundant with observations, less sensitive to actions, and less influential in planning.
We therefore train the scene predictor solely through trajectory imitation.

\paragraph{Scene Encoder.}
In streaming SimpleAD, the scene encoder consists of two modules: a SceneObserver with the same architecture as the single-frame scene encoder (Eq.~\ref{eq:scene_encoder1}), and a posterior corrector that fuses these observations with the scene prior.
At the current frame $t$, the SceneObserver first extracts observations:
\begin{equation}
  \begin{aligned}
    \tilde{Q}^{t}_{\text{scene}} &= \text{SceneObserver}(\mathcal{I}^{t}).
  \end{aligned}
  \label{eq:scene_observer}
\end{equation}

Prior methods~\cite{li2025enhancing, li2025ssr} use future-feature prediction as auxiliary supervision.
SimpleAD performs predict--update temporal modeling during both training and inference, fusing the predicted scene prior $Q^{t-1,t}_{\text{scene}}$ with current observation tokens $\tilde{Q}^{t}_{\text{scene}}$ through a posterior corrector.
This update produces an enriched posterior scene representation for planning and is implemented with a simple cross-attention module:
\begin{equation}
  \begin{aligned}
    Q^{t}_{\text{scene}} &= \mathrm{CrossAttn}(Q=\tilde{Q}^{t}_{\text{scene}}, K,V=Q^{t-1, t}_{\text{scene}}).
  \end{aligned}
  \label{eq:scene_encoder2}
\end{equation}

The posterior tokens $Q^{t}_{\text{scene}}$ replace $\tilde{Q}^{t}_{\text{scene}}$ in the waypoint decoder (Eq.~\ref{eq:waypoint_decoder}), which predicts the ego trajectory $T^{t}_{\text{plan}}$.

\paragraph{Training.}
Streaming SimpleAD is trained using a sliding-window strategy.
Each window contains the previous frame $t-1$ and the current frame $t$.
For every timestamp within the window, we only compute the trajectory imitation loss $\mathcal{L}_{\text{traj}}$, and aggregate them across all steps.
Notably, reconstruction supervision is not used, as discussed above.
As a perception-free method, SimpleAD further eliminates explicit perception supervision, requiring neither perception heads nor corresponding annotations.
The overall training objective is formulated as:
\begin{equation}
  \mathcal{L}_{\text{total}} =
  \sum_{t_w \in \{t-1,\, t\}}
  \mathcal{L}_{\text{traj}}^{t_w}.
  \label{eq:training_loss}
\end{equation}

Through end-to-end trajectory supervision, the scene predictor learns action-conditioned latent transitions that propagate historical information as task-relevant priors for subsequent observation updates and planning.

\section{Experiments}
\subsection{Datasets and Implementation Details}

\paragraph{NAVSIM~\cite{dauner2024navsim}}
is a large-scale non-reactive AD benchmark built on nuPlan~\cite{caesar2021nuplan}.
The \texttt{navtrain} and \texttt{navtest} splits contain approximately 103K and 12K samples, respectively.
Each sample provides the current frame and 3 historical frames spanning 1.5 s at 2 Hz, with images from 8 cameras and aggregated LiDAR point clouds.
We predict 8 waypoints over 4 s.
On NAVSIM v1, we report Predictive Driver Model Score (PDMS) on \texttt{navtest}.
Its components are No At-Fault Collision (NC), Drivable Area Compliance (DAC), Time to Collision (TTC), Comfort (Comf.), and Ego Progress (EP).
For NAVSIM v2~\cite{Cao2025CORL}, we report the extended score (EPDMS) on \texttt{navhard} under two-stage pseudo-simulation.
We also report single-stage EPDMS on \texttt{navtest} for reference.
To assess planning stability across frames, we use Trajectory Prediction Consistency (TPC)~\cite{song2025don}.
TPC measures the displacement between overlapping segments of consecutive plans after coordinate alignment.
We report mean TPC in meters over prediction horizons of 1, 2, and 3\,s.
Lower TPC indicates closer agreement between plans.

Following prior work, we resize the concatenated front-left, front, and front-right images to $256\times1024$ for ResNet-34.
With V-JEPA2, each step uses 2 consecutive front-camera images.
Scene tokens, planning queries, action-conditioned tokens, and predicted tokens are all 256-dimensional.
The waypoint decoder, scene predictor, and posterior corrector each use three transformer decoder layers.
We add a linear projection of ego velocity and acceleration to each planning query.
Ego pose is excluded to prevent shortcut learning~\cite{bevplanner}, which is particularly detrimental in streaming E2EAD.
Prediction interval $\Delta t$ is 0.5\,s.
We train SimpleAD with ResNet-34 for 20 epochs on 8 NVIDIA H20 GPUs using AdamW with a total batch size of 64 and a learning rate of $4\times10^{-4}$.
We initialize V-JEPA2 with the driving-domain checkpoint from Drive-JEPA~\cite{wang2026drivejepa} and fine-tune SimpleAD end to end for 40 epochs using Adam with a learning rate of $10^{-4}$ and an effective batch size of 64.
We evaluate the \mbox{V-JEPA2} variant of \mbox{SimpleAD} on NAVSIM v2 using its NAVSIM v1 checkpoint without further training.
Inference speed is measured on NVIDIA H20 and L20 GPUs.

\paragraph{HUGSIM~\cite{zhou2025hugsim}}
is a photorealistic closed-loop AD benchmark featuring diverse real-world driving scenarios of varying difficulty.
Given predicted waypoints, HUGSIM continuously updates the ego state, surrounding actors, and rendered observations.
It complements NAVSIM by evaluating temporal E2EAD under compounding errors, dynamic interactions, and distribution shifts over long horizons.
We report Route Completion (RC) and the HUGSIM Driving Score (HD-Score), defined as RC multiplied by the time-averaged driving score based on NC, DAC, TTC, and Comf.
We evaluate zero-shot transfer from NAVSIM v1 using the \mbox{V-JEPA2} variant of \mbox{SimpleAD}.
Each model predicts waypoints from rendered RGB images and ego states for LQR-based control.

\begin{table*}[t]
  \centering
  \small
  \setlength{\tabcolsep}{0.3pt}
  \begin{tabular}{l|cccc|cccccc}
    \toprule
    Method & Input & Backbone & Traj. & Supervision & NC$\uparrow$ & DAC$\uparrow$ & TTC$\uparrow$ & Comf.$\uparrow$ & EP$\uparrow$ & PDMS$\uparrow$ \\
    \midrule
    \multicolumn{11}{c}{\textit{Perception-Based}} \\
    \midrule
    UniAD~\cite{hu2023planning} & C \& T & ResNet-34 & 1 & $\mathbb{E}$, $\mathbb{D}$, $\mathbb{Y}$, $\mathbb{G}$ & 97.8 & 91.9 & 92.9 & 100 & 78.8 & 83.4 \\
    DiffusionDrive~\cite{liao2025diffusiondrive} & C \& L & ResNet-34 & 20 & $\mathbb{E}$, $\mathbb{D}$, $\mathbb{Y}$ & 98.2 & 96.2 & 94.7 & 100 & 82.2 & 88.1 \\
    DiffusionDrive~\cite{liao2025diffusiondrive}$\dagger$ & C & ResNet-34 & 20 & $\mathbb{E}$, $\mathbb{D}$, $\mathbb{Y}$ & 98.0 & 95.2 & 93.9 & 100 & 81.5 & 86.9 \\
    WoTE~\cite{li2025wote} & C \& L & ResNet-34 & 256 & $\mathbb{E}$, $\mathbb{D}$, $\mathbb{Y}$, $\mathbb{Q}$ & 98.5 & 96.8 & 94.9 & 99.9 & 81.9 & 88.3 \\
    WoTE~\cite{li2025wote}$\dagger$ & C & ResNet-34 & 256 & $\mathbb{E}$, $\mathbb{D}$, $\mathbb{Y}$, $\mathbb{Q}$ & 97.7 & 94.2 & 92.4 & 96.1 & 80.7 & 84.8 \\
    SeerDrive~\cite{zhang2025seerdrive} & C \& L & ResNet-34 & 256 & $\mathbb{E}$, $\mathbb{D}$, $\mathbb{Y}$, $\mathbb{Q}$ & 98.4 & 97.0 & 94.9 & 99.9 & 83.2 & 88.9 \\
    SeerDrive~\cite{zhang2025seerdrive}$\dagger$ & C & ResNet-34 & 256 & $\mathbb{E}$, $\mathbb{D}$, $\mathbb{Y}$, $\mathbb{Q}$ & 97.3 & 94.5 & 92.1 & 99.5 & 81.9 & 85.7 \\
    Hydra-MDP++~\cite{li2025hydra} & C \& T & ResNet-34 & 8192 & $\mathbb{E}$, $\mathbb{Q}$ & 97.6 & 96.0 & 93.1 & 100 & 80.4 & 86.6 \\
    VADv2~\cite{jiang2026vadv2} & C \& T & ResNet-34 & 8192 & $\mathbb{E}$, $\mathbb{D}$, $\mathbb{M}$ & 98.3 & 97.4 & 95.7 & 100 & 82.3 & 89.3 \\
    DriveSuprim~\cite{yao2026drivesuprim} & C & ResNet-34 & 8192 & $\mathbb{E}$, $\mathbb{Q}$ & 97.8 & 97.3 & 93.6 & 100 & 86.7 & 89.9 \\
    TwinFlux~\cite{zhu2026twinflux} & C \& L & ResNet-34 & 10 & $\mathbb{D}$, $\mathbb{M}$, $\mathbb{Q}$ & 99.1 & 97.5 & 96.9 & 100 & 83.7 & 90.1 \\
    HAD~\cite{yao2026had} & C \& L & ResNet-34 & 20 & $\mathbb{D}$, $\mathbb{Y}$, $\mathbb{E}$, $\mathbb{RL}$ & 98.2 & 97.3 & 97.5 & 100 & 87.4 & 90.2 \\
    iPad~\cite{guo2025ipad} & C & ResNet-34 & 64 & $\mathbb{E}$, $\mathbb{D}$, $\mathbb{M}$, $\mathbb{Q}$ & 98.6 & 98.3 & 94.9 & 100 & 88.0 & 91.7 \\
    \midrule
    \multicolumn{11}{c}{\textit{Perception-Free}} \\
    \midrule
    LAW~\cite{li2025enhancing} & C & ResNet-34 & 1 & $\mathbb{E}$, $\mathbb{L}$ & 96.4 & 95.4 & 88.7 & 99.9 & 81.7 & 84.6 \\
    World4Drive~\cite{zheng2025world4drive} & C \& T & ResNet-34 & 18 & $\mathbb{E}$, $\mathbb{L}$, $\mathbb{S}$ & 97.4 & 94.3 & 92.8 & 100 & 79.9 & 85.1 \\
    Epona~\cite{zhang2025epona} & C \& T & DCAE~\cite{chen2024deep} & 1 & $\mathbb{E}$, $\mathbb{L}^\mathrm{img}$ & 97.9 & 95.1 & 93.8 & 99.9 & 80.4 & 86.2 \\
    WorldRFT~\cite{yang2026worldrft} & C & VGGT~\cite{wang2025vggt} & 1 & $\mathbb{E}$, $\mathbb{L}$, $\mathbb{S}$ & 97.5 & 96.0 & 94.0 & 100 & 80.9 & 87.0 \\
    ResWorld~\cite{zhang2026resworld} & C \& L \& T & ResNet-34 & 1 & $\mathbb{E}$ & 98.1 & 95.6 & 94.3 & 100 & 81.8 & 87.3 \\
    WorldRFT~\cite{yang2026worldrft} & C & VGGT~\cite{wang2025vggt} & 1 & $\mathbb{E}$, $\mathbb{L}$, $\mathbb{S}$, $\mathbb{RL}$ & 97.8 & 96.8 & 94.0 & 100 & 81.7 & 87.8 \\
    Drive-JEPA~\cite{wang2026drivejepa} & C \& T & V-JEPA2~\cite{assran2025vjepa2} & 1 & $\mathbb{E}$, $\mathbb{L}\ddagger$ & 98.7 & 96.2 & 95.5 & 100 & 82.9 & 89.0 \\
    DriveLaW~\cite{xia2025drivelaw} & C \& T & LTX-Video~\cite{hacohen2024ltx} & 1 & $\mathbb{E}$, $\mathbb{L}^\mathrm{img}$ & 99.0 & 97.1 & 96.7 & 100 & 81.3 & 89.1 \\
    \midrule
    \textbf{SimpleAD (Ours)} & C \& T & ResNet-34 & \textbf{1} & $\mathbb{E}$ & 97.7 & 95.6 & 93.1 & 99.9 & 81.4 & \textbf{86.7} \\
    \textbf{SimpleAD (Ours)} & C \& T & V2-99~\cite{lee2020centermask} & \textbf{1} & $\mathbb{E}$ & 98.1 & 95.8 & 94.1 & 99.9 & 81.6 & \textbf{87.3} \\
    \textbf{SimpleAD (Ours)} & C \& T & V-JEPA2~\cite{wang2026drivejepa} & \textbf{1} & $\mathbb{E}$, $\mathbb{L}\ddagger$ & 98.8 & 97.2 & 95.7 & 100 & 83.6 & \textbf{89.7} \\
    \bottomrule
  \end{tabular}
  \caption{Comparison of E2E planning results on the NAVSIM v1 \texttt{navtest} set.
    C: Camera.
    L: LiDAR.
    T: Temporal.
    $\mathbb{E}$: Imitation learning from the expert trajectories. $\mathbb{D}$: 3D Object Detection. $\mathbb{M}$: HD Vectorized Map. $\mathbb{S}$: 2D Semantic Segmentation.
    $\mathbb{Y}$: BEV Semantic Map Segmentation. $\mathbb{G}$: BEV Grid Occupancy. $\mathbb{L}$: Reconstruction Loss.
    $\mathbb{Q}$: Driving-quality Scoring. $\mathbb{RL}$: Reinforcement Learning Reward.
    $\dagger$: our camera-only implementation, where LTF replaces TransFuser.
    $\ddagger$: During pretraining, only the visual backbone is optimized through masked reconstruction learning.}
  \label{tab:e2ead_compare}
\end{table*}

\begin{figure*}[t]
  \centering
  \includegraphics[width=1.0\textwidth]{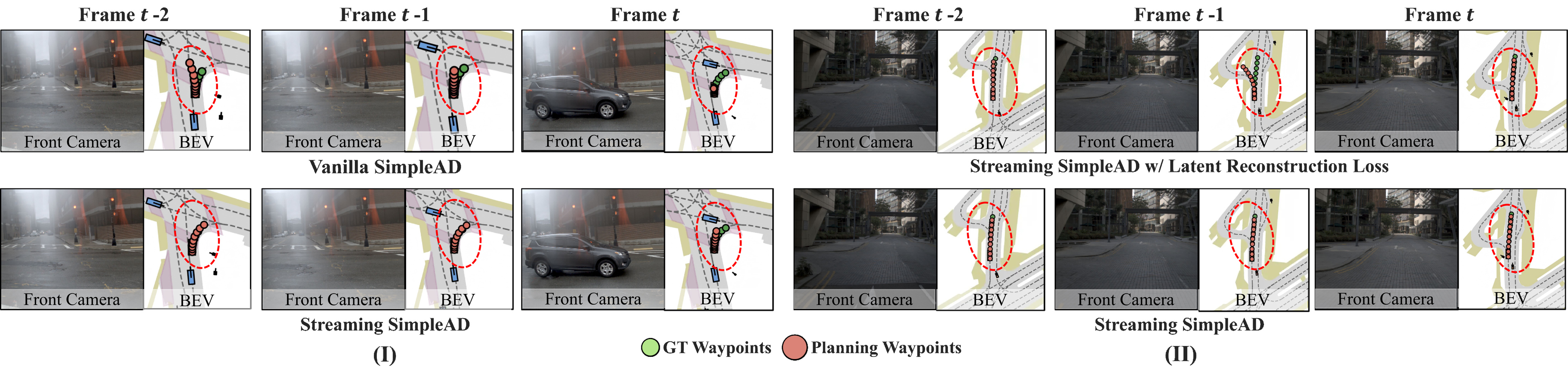}
  \caption{Visualization of planning waypoints on the NAVSIM \texttt{navtest} set.}
  \label{fig:simplead_viz_suppl}
\end{figure*}

\subsection{Comparative Evaluation}

\paragraph{NAVSIM.}
With \mbox{ResNet-34}, \mbox{SimpleAD} achieves 86.7 PDMS on \texttt{navtest}, as shown in Table~\ref{tab:e2ead_compare}.
Despite omitting semantic embeddings and multimodal trajectory decoding, it outperforms \mbox{World4Drive} in both PDMS and EP.
Appendix~Table~\ref{tab:resource_analysis} shows that it achieves higher throughput than \mbox{WoTE} and \mbox{SeerDrive} on both GPUs and \mbox{Drive-JEPA} on the L20.
Scaling the backbone to \mbox{V2-99} and \mbox{V-JEPA2} improves PDMS to 87.3 and 89.7, respectively.
The \mbox{V-JEPA2} variant surpasses the strongest evaluated perception-free baseline by 0.6 PDMS points while remaining competitive with several perception-based methods.
As shown in Table~\ref{tab:navsim_v2}, SimpleAD achieves 90.1 and 33.7 EPDMS on \texttt{navtest} and \texttt{navhard}, respectively, outperforming the compared methods on both splits.
With the same V-JEPA2 backbone, SimpleAD outperforms Drive-JEPA by 0.6 and 1.9 EPDMS points on \texttt{navtest} and \texttt{navhard}, respectively.
These results provide additional evidence of its generalization to challenging driving scenarios.

\begin{table}[t]
  \centering
  \small
  \setlength{\tabcolsep}{1mm}
  \begin{tabular}{lcc}
    \toprule
    & \multicolumn{2}{c}{EPDMS$\uparrow$} \\
    \cmidrule(lr){2-3}
    Method & \texttt{navtest} & \texttt{navhard} \\
    \midrule
    DriveVLA-W0~\cite{li2026drivevla} & 86.1 & 24.4 \\
    Latent-WAM~\cite{wang2026latent} & 89.3 & -- \\
    DriveLaW~\cite{xia2025drivelaw} & 88.6 & 30.6 \\
    Drive-JEPA~\cite{wang2026drivejepa}$^{\dagger}$ & 89.5 & 31.8 \\
    Metis~\cite{li2026metis} & 89.5 & 32.2 \\
    HAD-L~\cite{yao2026had} & 88.5 & 32.3 \\
    \midrule
    \textbf{SimpleAD} & \textbf{90.1} & \textbf{33.7} \\
    \bottomrule
  \end{tabular}
  \caption{Comparison on NAVSIM v2.
    The backbone of SimpleAD is V-JEPA2.
    $^{\dagger}$: Our reproduction.}
  \label{tab:navsim_v2}
\end{table}

\paragraph{HUGSIM.}

Table~\ref{tab:hugsim_zero_shot} reports the zero-shot closed-loop results on HUGSIM.
With a comparable V-JEPA2 backbone~\cite{wang2026drivejepa}, SimpleAD outperforms Drive-JEPA in both overall RC (54.6 vs.\ 51.7) and HD-Score (44.4 vs.\ 41.5).
It achieves consistent gains across the Easy, Medium, and Hard levels while remaining competitive on Extreme, demonstrating robust performance under increasingly challenging conditions.
SimpleAD also surpasses several advanced perception-based methods without fine-tuning, highlighting its strong cross-benchmark generalization.

\begin{table}[t]
  \centering
  \small
  \setlength{\tabcolsep}{1.2pt}
  \begin{tabular}{l|ccccc|ccccc}
    \toprule
    & \multicolumn{5}{c|}{RC} & \multicolumn{5}{c}{HD-Score} \\
    \cmidrule{2-6}
    \cmidrule{7-11}
    Method & E & M & H & X & Avg. & E & M & H & X & Avg. \\
    \midrule
    VAD$^*$ & 51.3 & 31.1 & 25.3 & 26.5 & 31.4 & 36.3 & 9.5 & 8.0 & 11.5 & 13.4 \\
    MeanFuser & 76.7 & 41.1 & \textbf{37.9} & 28.4 & 46.0 & 67.1 & 24.3 & 21.5 & 11.0 & 31.0 \\
    UniAD$^*$ & 78.4 & 60.5 & 33.6 & 17.8 & 45.9 & 64.9 & 45.8 & 20.6 & 6.6 & 32.7 \\
    LTFv7 & 76.8 & 43.0 & 35.5 & 29.6 & 46.2 & 65.6 & 31.4 & \textbf{26.3} & 16.2 & 34.8 \\
    DrivoR & 80.9 & 50.5 & 33.8 & \textbf{47.1} & 49.8 & 73.3 & 34.6 & 18.8 & \textbf{32.5} & 35.7 \\
    Drive-JEPA$^{\dagger}$ & 83.2 & 65.7 & 29.2 & 26.7 & 51.7 & 74.5 & 55.2 & 18.0 & 16.6 & 41.5 \\
    \midrule
    \textbf{SimpleAD} & \textbf{86.4} & \textbf{69.6} & 33.6 & 26.5 & \textbf{54.6} & \textbf{77.8} & \textbf{58.8} & 22.6 & 16.9 & \textbf{44.4} \\
    \bottomrule
  \end{tabular}
  \caption{Zero-shot performance on HUGSIM.
  \textit{E}: Easy, \textit{M}: Medium, \textit{H}: Hard, \textit{X}: Extreme. $^*$: Results reported in~\cite{kirby2026driving}.
    $^{\dagger}$: Our reproduction.}
  \label{tab:hugsim_zero_shot}
\end{table}

\subsection{Ablation Studies and Qualitative Analysis}

\paragraph{Effect of Historical Information Integration.}
As shown in Table~\ref{tab:past_token_source}, incorporating historical information through predicted scene tokens improves planning performance over vanilla \mbox{SimpleAD}.
Moreover, the lower mean TPC in Table~\ref{tab:temporal_diagnostics} indicates improved trajectory consistency across frames.
The consistent gains with \mbox{ResNet-34} and \mbox{V-JEPA2} suggest that temporal modeling in \mbox{SimpleAD} generalizes across backbones.
With \mbox{ResNet-34}, \mbox{SimpleAD} also outperforms the direct fusion baselines in Appendix~Table~\ref{tab:direct_history_fusion}.

\paragraph{Effect of Scene Predictor.}
As shown in Table~\ref{tab:past_token_source}, using predicted scene tokens improves PDMS from 86.0 to 86.7 with \mbox{ResNet-34} compared with directly reusing previous-frame observation tokens.
This advantage becomes more pronounced when current-frame observations and posterior correction are excluded.
Table~\ref{tab:predictor_corrector} shows that rolling out predicted tokens instead of reusing past observation improves PDMS from 72.6 to 83.2, yielding a 10.6-point gain.
Appendix~Table~\ref{tab:module_design} further shows that conditioning scene prediction on the previous plan benefits downstream planning.
To investigate what predicted priors encode about the current scene, we fit linear probes to frozen scene tokens.
As shown in Table~\ref{tab:state_readout}, the probes recover task-relevant states more accurately from predicted priors than from current-frame observation tokens, with a joint-state nMSE of 0.32 versus 0.58.
These results suggest that predicting scene evolution helps capture task-relevant information about the current scene, providing more informative priors for posterior correction and planning.

\paragraph{Effect of Posterior Corrector.}
The posterior corrector refines the temporal priors by integrating them with current observations.
As shown in Table~\ref{tab:predictor_corrector}, adding the posterior corrector improves PDMS from 83.2 to 86.7, yielding a 3.5 PDMS gain.
This confirms that predicted priors alone are insufficient for accurate current-frame planning, while observation-guided correction is essential for obtaining posterior scene representations.
Appendix~Table~\ref{tab:module_design} further shows that cross-attention performs best.

\begin{table}[t]
  \centering
  \small
  \setlength{\tabcolsep}{1pt}
  \begin{tabular*}{\columnwidth}{@{\extracolsep{\fill}}lcccccc@{}}
    \toprule
    Historical Info & $\mathbb{L}$ & NC$\uparrow$ & DAC$\uparrow$ & TTC$\uparrow$ & EP$\uparrow$ & PDMS$\uparrow$ \\
    \midrule
    \multicolumn{7}{@{}l}{\textit{ResNet-34}} \\
    \multirow[t]{2}{*}{None} & $\times$ & 97.3 & 91.8 & 92.1 & 77.5 & 82.7 \\
    & $\checkmark$\,(0.5\,s, 0.2) & 97.1 & 92.0 & 92.1 & 77.4 & 82.7 \\
    \addlinespace[2pt]
    Past Obs. & $\times$ & 97.5 & 94.8 & \textbf{93.2} & 80.7 & 86.0 \\
    \addlinespace[2pt]
    \multirow[t]{5}{*}{Predicted Tokens} & $\times$ & \textbf{97.7} & \textbf{95.6} & 93.1 & \textbf{81.4} & \textbf{86.7} \\
    & $\checkmark$\,(0.5\,s, 0.1) & 97.6 & 95.0 & \textbf{93.2} & 80.9 & 86.2 \\
    & $\checkmark$\,(0.5\,s, 0.2) & 97.6 & 95.0 & 93.1 & 80.9 & 86.1 \\
    & $\checkmark$\,(0.5\,s, 0.5) & 97.6 & 94.7 & 92.9 & 80.5 & 85.7 \\
    & $\checkmark$\,(1.5\,s, 0.2) & 97.6 & 95.2 & 92.9 & 81.0 & 86.1 \\
    \midrule
    \multicolumn{7}{@{}l}{\textit{V-JEPA2}} \\
    None & $\times$ & 98.6 & 95.8 & 95.1 & 81.8 & 87.8 \\
    Past Obs. & $\times$ & 98.6 & 94.2 & 95.1 & 81.0 & 86.6 \\
    \addlinespace[2pt]
    \multirow[t]{2}{*}{Predicted Tokens} & $\times$ & \textbf{98.8} & \textbf{97.2} & \textbf{95.7} & \textbf{83.6} & \textbf{89.7} \\
    & $\checkmark$\,(0.5\,s, 0.2) & 98.6 & 95.9 & 95.0 & 82.5 & 88.1 \\
    \bottomrule
  \end{tabular*}
  \caption{Temporal priors and reconstruction
    supervision on NAVSIM v1 \texttt{navtest}.
    Both Past Obs.\ and Predicted Tokens use
    the posterior corrector.
    $\mathbb{L}$ denotes reconstruction loss,
    with settings shown as (target horizon,
    loss weight).}
  \label{tab:past_token_source}
\end{table}

\begin{table}[t]
  \centering
  \setlength{\tabcolsep}{0.5pt}
  \begin{tabular}{l|c|ccccc}
    \toprule
    Historical Prior & Corrector & NC$\uparrow$ & DAC$\uparrow$ & TTC$\uparrow$ & EP$\uparrow$ & PDMS$\uparrow$ \\
    \midrule
    Past Obs. Rollout & $\times$ & 92.9 & 85.9 & 84.8 & 69.1 & 72.6 \\
    Predicted Tokens & $\times$ & 96.7 & 93.0 & 91.8 & 78.0 & 83.2 \\
    Predicted Tokens & $\checkmark$ & \textbf{97.7} & \textbf{95.6} & \textbf{93.1} & \textbf{81.4} & \textbf{86.7} \\
    \bottomrule
  \end{tabular}
  \caption{Disentangling the effects of predictor and corrector.}
  \label{tab:predictor_corrector}
\end{table}

\begin{table}[t]
  \centering
  \small
  \renewcommand{\arraystretch}{1.03}
  \setlength{\tabcolsep}{3pt}
  \begin{tabular*}{\columnwidth}{@{\extracolsep{\fill}}cccccc@{}}
    \toprule
    Temporal & $\mathbb{L}$ & TPC (m)$\downarrow$ & RPC & $\Delta\mathrm{PDMS}$ & PDMS$\uparrow$ \\
    \midrule
    $\times$ & $\times$ & 0.58 & -- & -- & 82.7 \\
    $\checkmark$ & $\times$ & \textbf{0.44} & 0.93 & $-2.6$ & \textbf{86.7} \\
    $\checkmark$ & $\checkmark$ & 0.47 & 0.22 & $-0.6$ & 86.1 \\
    \bottomrule
  \end{tabular*}
  \caption{Temporal diagnostics on NAVSIM v1 \texttt{navtest}.
    For swap tests with reconstruction loss $\mathbb{L}$, we use a 0.5\,s target and $\lambda_{\mathrm{rec}}=0.2$.
    Both tests use random pairs without retraining.
    For a pair with priors $p$ and $p_{\mathrm{pair}}$, swapping only the action changes $p$ to $p_{\mathrm{swap}}$.
    Relative prior change (RPC) is the mean of $\lVert p_{\mathrm{swap}}-p\rVert/\lVert p_{\mathrm{pair}}-p\rVert$ over pairs.
    For prior swaps, $\Delta\mathrm{PDMS}=\mathrm{PDMS}_{\mathrm{swap}}-\mathrm{PDMS}_{\mathrm{orig}}$.}
  \label{tab:temporal_diagnostics}
\end{table}

\begin{table}[t]
  \centering
  \small
  \renewcommand{\arraystretch}{1.03}
  \setlength{\tabcolsep}{3pt}
  \begin{tabular*}{\columnwidth}{@{\extracolsep{\fill}}lcc@{}}
    \toprule
    State & Current Obs. & Predicted Prior \\
    \midrule
    Ego State & 0.59 & \textbf{0.18} \\
    Lead-Vehicle State & 0.57 & \textbf{0.46} \\
    Joint State & 0.58 & \textbf{0.32} \\
    \bottomrule
  \end{tabular*}
  \caption{Normalized mean squared error (nMSE) of linear probes on NAVSIM v1 \texttt{navtest}.
    Ego State covers speed, yaw rate, and longitudinal acceleration.
    Lead-Vehicle State covers longitudinal distance, speed, and acceleration.
    Joint State combines all six variables.}
  \label{tab:state_readout}
\end{table}

\paragraph{Effect of Reconstruction Supervision.}
As shown in Table~\ref{tab:past_token_source}, adding reconstruction loss reduces PDMS from 86.7 to 86.1 with \mbox{ResNet-34} and from 89.7 to 88.1 with V-JEPA2.
With \mbox{ResNet-34}, this degradation persists across the tested loss weights and reconstruction horizons.
Table~\ref{tab:temporal_diagnostics} further shows that reconstruction increases TPC, indicating less consistent plans.
To investigate how reconstruction affects the predicted prior, we conduct two inference-time interventions.
Reconstruction reduces the relative prior change under action swaps from 0.93 to 0.22.
Meanwhile, swapping predicted priors reduces PDMS by only 0.6 points with reconstruction, compared with 2.6 points without it.
These results suggest that reconstruction makes the predicted prior less sensitive to actions and the planner less reliant on it, potentially hindering the learning of task-relevant priors.

\paragraph{Visualization.}
As shown in Fig.~\ref{fig:simplead_viz_suppl}(I), streaming SimpleAD better captures surrounding vehicle motion and generates more complete trajectories than vanilla SimpleAD.
Introducing reconstruction supervision distorts the predicted trajectories and compromises temporal consistency, as illustrated in Fig.~\ref{fig:simplead_viz_suppl}(II) and corroborated by the higher TPC in Table~\ref{tab:temporal_diagnostics}.

\section{Conclusion}

We present SimpleAD, a scene-centric and perception-free E2EAD framework that improves temporal modeling for holistic scene representation.
It represents scenes with sparse scene tokens and models temporal propagation via a predict--update process.
Specifically, an action-conditioned transformer predicts future scene tokens through latent world modeling, providing task-relevant priors learned solely through trajectory imitation.
These priors are then integrated with current observations by a cross-attention temporal encoder, producing refined posterior scene representations for planning.
On NAVSIM v1, SimpleAD achieves 86.7 PDMS at 86.2~FPS with \mbox{ResNet-34}.
With \mbox{V-JEPA2}, it reaches 89.7 PDMS, outperforming other evaluated perception-free methods while remaining competitive with perception-based approaches.
This variant also delivers strong performance on both NAVSIM v2 splits and generalizes well to HUGSIM in zero-shot closed-loop evaluation.

\section*{Acknowledgments}
We thank Mingyuan Sun for his invaluable assistance with this research.
This work was supported by the National Natural Science Foundation of China (Grant No.~62073101) and the Self-Planned Task (SKLRS202501E) of SKLRS (HIT) of China.

\bibliography{aaai2027}

\clearpage
\appendix
\setcounter{secnumdepth}{0}

\section{Appendix}

This appendix provides further implementation details, additional experiments, and qualitative results for SimpleAD.
\begin{itemize}
  \item \textbf{Further Implementation Details.} We provide the implementation details and training variants for transferring the V-JEPA2 backbone to SimpleAD.
  \item \textbf{Additional Experiments.} We evaluate temporal priors across random seeds and investigate module design, inference efficiency, camera configurations, and temporal fusion strategies.
  \item \textbf{Qualitative Results.} We present attention-map visualizations and closed-loop results on HUGSIM to further illustrate the temporal modeling capability of SimpleAD.
\end{itemize}

\subsection{Further Implementation Details}
\label{app:vjepa_transfer}

\paragraph{Larger Backbone Transfer.}
We replace the lightweight image encoder with a V-JEPA2 ViT-L backbone initialized from the driving-domain checkpoint released with Drive-JEPA.
During its driving-domain pre-training, V-JEPA2 processes pairs of consecutive front-camera frames.
Accordingly, at each timestamp, the SimpleAD-JEPA scene observer takes two consecutive front-view images as a short video clip and encodes them into 1024-dimensional visual tokens.
The ego-status input includes velocity and acceleration, while ego pose and navigation commands are excluded.
The visual tokens are spatially pooled and linearly projected into the 256-dimensional scene-token space.
The remaining architecture, including the scene predictor, posterior corrector, and planning decoder, is kept unchanged.
The entire model is supervised solely by an L1 imitation loss on the expert trajectory, without auxiliary perception or representation learning supervision.
The model is trained end to end for 40 epochs using Adam with a learning rate of \(1\times10^{-4}\) and an effective batch size of 64.
The visual backbone is jointly fine-tuned with the remaining SimpleAD components.
This transfer preserves the original predict--update formulation while incorporating stronger self-supervised spatio-temporal representations.

\subsection{Additional Experiments}

\subsubsection{Stability Across Random Seeds.}
\label{app:vjepa_seeds}
For \mbox{SimpleAD} with \mbox{V-JEPA2}, we use the results from the main paper as the seed~0 reference and report two additional runs for each variant.
As shown in Table~\ref{tab:vjepa_seeds}, predicted priors yield the highest PDMS for each seed and the smallest standard deviation across seeds.
These results suggest that predicted priors improve planning performance while reducing sensitivity to the choice of random seed.

\par\medskip
\noindent\begin{minipage}{\columnwidth}
  \centering
  \small
  \setlength{\tabcolsep}{2pt}
  \begin{tabular*}{\linewidth}{@{\extracolsep{\fill}}l|cccc@{}}
    \toprule
    Historical Info & Seed 0 & Seed 1 & Seed 2 & Mean $\pm$ Std \\
    \midrule
    None & 87.8 & 83.8 & 88.8 & $86.8\pm2.6$ \\
    Past Obs. & 86.6 & 88.7 & 88.2 & $87.8\pm1.1$ \\
    Predicted Tokens & \textbf{89.7} & \textbf{90.0} & \textbf{89.0} & $\mathbf{89.6\pm0.5}$ \\
    \bottomrule
  \end{tabular*}
  \captionof{table}{Effect of temporal priors on planning stability across random seeds.}
  \label{tab:vjepa_seeds}
\end{minipage}\par

\subsubsection{Module Design Ablations.}
\label{app:module_design}
As shown in Table~\ref{tab:module_design}, conditioning scene prediction on the previous plan improves PDMS by 0.3 points with MLN and 0.1 points with token concatenation.
This suggests that directly modulating scene tokens more effectively incorporates action information.
For posterior correction, cross-attention between current observations and predicted priors yields higher PDMS than both self-attention and GRU-based fusion~\cite{chung2014gru}.

\par\medskip
\noindent\begin{minipage}{\columnwidth}
  \centering
  \small
  \setlength{\tabcolsep}{1.0pt}
  \begin{tabular*}{\linewidth}{@{\extracolsep{\fill}}l|cccccc@{}}
    \toprule
    Design & NC$\uparrow$ & DAC$\uparrow$ & TTC$\uparrow$ & Comf.$\uparrow$ & EP$\uparrow$ & PDMS$\uparrow$ \\
    \midrule
    \multicolumn{7}{@{}l}{\textit{Action Conditioning Block}} \\
    w/o & \textbf{97.7} & 95.1 & 93.2 & \textbf{100.0} & 81.1 & 86.4 \\
    Concat & \textbf{97.7} & 95.2 & \textbf{93.3} & \textbf{100.0} & 81.3 & 86.5 \\
    Ours & \textbf{97.7} & \textbf{95.6} & 93.1 & 99.9 & \textbf{81.4} & \textbf{86.7} \\
    \midrule
    \multicolumn{7}{@{}l}{\textit{Posterior Corrector}} \\
    GRU~\cite{chung2014gru} & 97.5 & 95.2 & \textbf{93.2} & \textbf{100.0} & 80.9 & 86.2 \\
    SelfAttn & \textbf{97.7} & 95.3 & 93.0 & \textbf{100.0} & 81.1 & 86.3 \\
    CrossAttn & \textbf{97.7} & \textbf{95.6} & 93.1 & 99.9 & \textbf{81.4} & \textbf{86.7} \\
    \bottomrule
  \end{tabular*}
  \captionof{table}{Ablation studies on module designs.
  Concat directly concatenates planning tokens with scene tokens.
  SelfAttn concatenates current and predicted tokens for self-attn.}
  \label{tab:module_design}
\end{minipage}\par

\subsubsection{Computational Efficiency.}
\label{app:inference_efficiency}
The \mbox{ResNet-34} variant of \mbox{SimpleAD} has 31.6M parameters, compared with 63.9M for \mbox{WoTE}~\cite{li2025wote} and 66.0M for \mbox{SeerDrive}~\cite{zhang2025seerdrive}.
On the H20, it achieves 86.2~FPS, yielding $1.6\times$ and $2.1\times$ the throughput of \mbox{WoTE} and \mbox{SeerDrive}, respectively.
This advantage persists on the L20, where \mbox{SimpleAD} achieves 101.5~FPS at 9.9\,ms per frame, more than twice the throughput of either baseline, as shown in Table~\ref{tab:resource_analysis}.
With \mbox{V-JEPA2}, \mbox{SimpleAD} runs at 49.7~FPS on the L20 and outperforms \mbox{Drive-JEPA} by 0.6 EPDMS points on NAVSIM v2 \texttt{navtest} with only 1.6\,ms of additional latency per frame.

\par\medskip
\noindent\begin{minipage}{\columnwidth}
  \centering
  \small
  \setlength{\tabcolsep}{3pt}
  \begin{tabular*}{\linewidth}{@{\extracolsep{\fill}}lcc@{}}
    \toprule
    Method & Percep. & FPS$\uparrow$ \\
    \midrule
    \multicolumn{3}{@{}l}{\textit{NVIDIA H20}} \\
    WoTE & $\checkmark$ & 53.5 \\
    SeerDrive & $\checkmark$ & 41.7 \\
    SimpleAD (ResNet-34) & $\times$ & \textbf{86.2} \\
    \midrule
    \multicolumn{3}{@{}l}{\textit{NVIDIA L20}} \\
    WoTE & $\checkmark$ & 44.4 \\
    SeerDrive & $\checkmark$ & 43.3 \\
    DriveLaW & $\times$ & 0.7 \\
    DriveVLA-W0 & $\times$ & 4.4 \\
    Drive-JEPA & $\times$ & 53.9 \\
    SimpleAD (ResNet-34) & $\times$ & \textbf{101.5} \\
    SimpleAD (V-JEPA2) & $\times$ & 49.7 \\
    \bottomrule
  \end{tabular*}
  \captionof{table}{Inference throughput on two GPUs. Percep.\ indicates explicit perception supervision.}
  \label{tab:resource_analysis}
\end{minipage}\par

\subsubsection{Camera Input Scaling.}
\label{app:camera_scaling}
We train all three \mbox{ResNet-34} configurations for 20 epochs.
As shown in Table~\ref{tab:camera_scaling}, the 5-camera and 8-camera models use wider inputs and more tokens but achieve lower PDMS than the 3-camera baseline.

\par\medskip
\noindent\begin{minipage}{\columnwidth}
  \centering
  \small
  \setlength{\tabcolsep}{2pt}
  \begin{tabular*}{\linewidth}{@{\extracolsep{\fill}}cccc@{}}
    \toprule
    Cameras & Input ($W\!\times\!H$) & Tokens & PDMS$\uparrow$ \\
    \midrule
    3 & $1024\times256$ & 256 & \textbf{86.7} \\
    5 & $2400\times256$ & 600 & 86.0 \\
    8 & $3840\times256$ & 960 & 85.5 \\
    \bottomrule
  \end{tabular*}
  \captionof{table}{Comparison of camera configurations on NAVSIM v1 \texttt{navtest}.}
  \label{tab:camera_scaling}
\end{minipage}\par

\subsubsection{Temporal Fusion Strategies.}
\label{app:direct_history_fusion}
The two baselines in Table~\ref{tab:direct_history_fusion} directly fuse observation tokens from consecutive frames without posterior correction.
\mbox{SimpleAD} combines current observation tokens with predicted scene priors and achieves 86.7 PDMS, compared with 86.2 for \mbox{Past Proj.}\ and 84.2 for \mbox{Past Concat.}

\par\medskip
\noindent\begin{minipage}{\columnwidth}
  \centering
  \small
  \setlength{\tabcolsep}{1.5pt}
  \begin{tabular*}{\linewidth}{@{\extracolsep{\fill}}lccccc@{}}
    \toprule
    Method & NC$\uparrow$ & DAC$\uparrow$ & TTC$\uparrow$ & EP$\uparrow$ & PDMS$\uparrow$ \\
    \midrule
    Past Concat. & 97.3 & 93.4 & 92.6 & 78.9 & 84.2 \\
    Past Proj. & \textbf{97.8} & 94.9 & \textbf{93.4} & 80.8 & 86.2 \\
    SimpleAD & 97.7 & \textbf{95.6} & 93.1 & \textbf{81.4} & \textbf{86.7} \\
    \bottomrule
  \end{tabular*}
  \captionof{table}{Temporal fusion strategies with \mbox{ResNet-34} on NAVSIM v1 \texttt{navtest}.
  Past Concat.\ joins observation tokens along the token dimension.
  Past Proj.\ applies a projection after channel-wise concatenation.}
  \label{tab:direct_history_fusion}
\end{minipage}\par

\subsection{Qualitative Results}
\subsubsection{Attention Map Visualization.}
\label{app:temporal_prior}

\begin{figure}[h]
  \centering
  \includegraphics[width=0.96\linewidth]{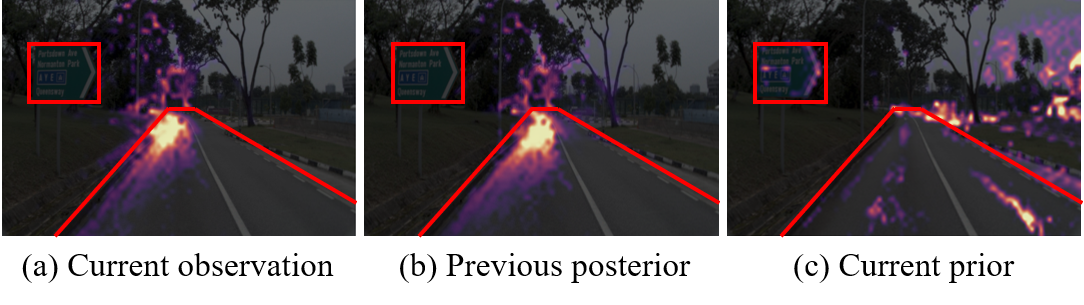}
  \caption{DINOv2-based token-summed attention maps of scene representations.}
  \label{fig:app_attnmap}
\end{figure}

In a separate visualization setup, we use a DINOv2-based visual encoder and a register-based tokenizer to visualize token-summed attention maps between current-frame image features and different scene representations.
As shown in Fig.~\ref{fig:app_attnmap}, observation and posterior tokens mainly preserve local image evidence, whereas predicted prior tokens provide more global structural cues, such as lane-center guidance.
This attention pattern is consistent with the interpretation of predicted scene tokens as task-relevant priors for planning.

\subsubsection{Closed-Loop Visualization on HUGSIM.}
\label{app:hugsim}

\begin{figure*}[t!]
  \centering
  \includegraphics[width=0.99\textwidth]{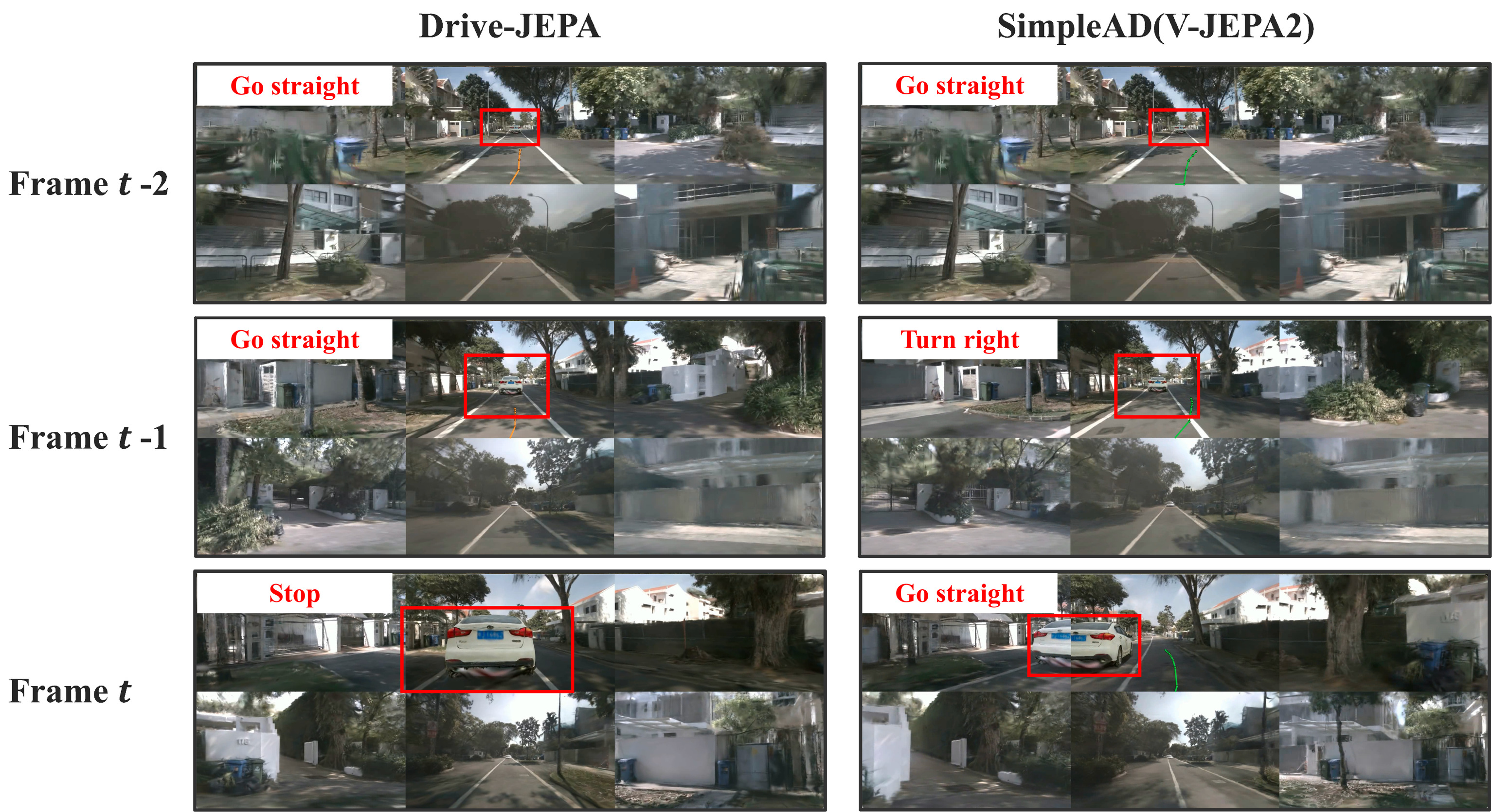}
  \par\vspace{0.5em}(IV) Comparison with a stationary lead vehicle.
  \caption{Qualitative closed-loop comparison of Drive-JEPA and SimpleAD--V-JEPA2 on HUGSIM across diverse road layouts and interactive traffic.
  (I)~Turning scene.
  (II)~Same-direction traffic.
  (III)~Oncoming traffic.
  (IV)~Stationary lead vehicle.}
  \label{fig:app_hugsim_viz}
\end{figure*}

We further evaluate the zero-shot generalization of SimpleAD-JEPA by directly transferring the model trained on NAVSIM to the closed-loop HUGSIM benchmark without additional training or fine-tuning.
Fig.~\ref{fig:app_hugsim_viz} compares Drive-JEPA and SimpleAD--V-JEPA2 in photorealistic closed-loop scenarios featuring diverse road layouts and interactive traffic.
Benefiting from the proposed predict--update temporal modeling, SimpleAD demonstrates more robust temporal reasoning than Drive-JEPA.
In particular, it responds more stably and accurately to dynamic agents, including sudden cut-ins (Fig.~\ref{fig:app_hugsim_viz}(II)) and oncoming vehicles (Fig.~\ref{fig:app_hugsim_viz}(III)).
SimpleAD also exhibits a strong understanding of static scene elements, including road geometry, topology, and stationary objects, enabling timely evasive maneuvers around roadside obstacles (Fig.~\ref{fig:app_hugsim_viz}(IV)) and more decisive turn execution (Fig.~\ref{fig:app_hugsim_viz}(I)).

\clearpage
\makeatletter
\setlength{\@dblfptop}{0pt}
\setlength{\@dblfpbot}{0pt plus 1fil}
\makeatother
\begin{figure*}[t!]
  \centering
  \includegraphics[width=0.99\textwidth]{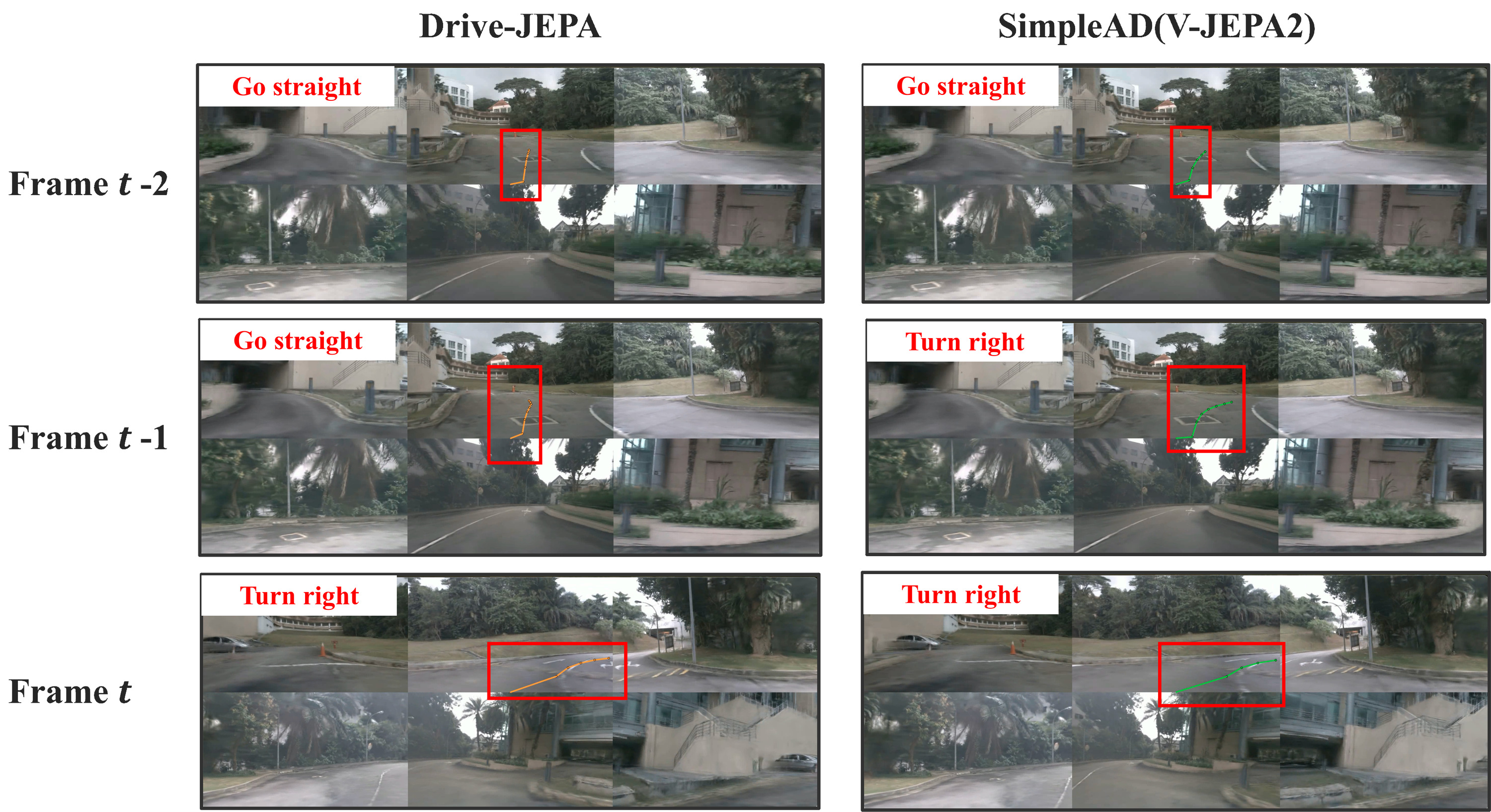}
  \par\vspace{0.5em}(I) Comparison in turning scene.
\end{figure*}

\begin{figure*}[t!]
  \centering
  \includegraphics[width=0.99\textwidth]{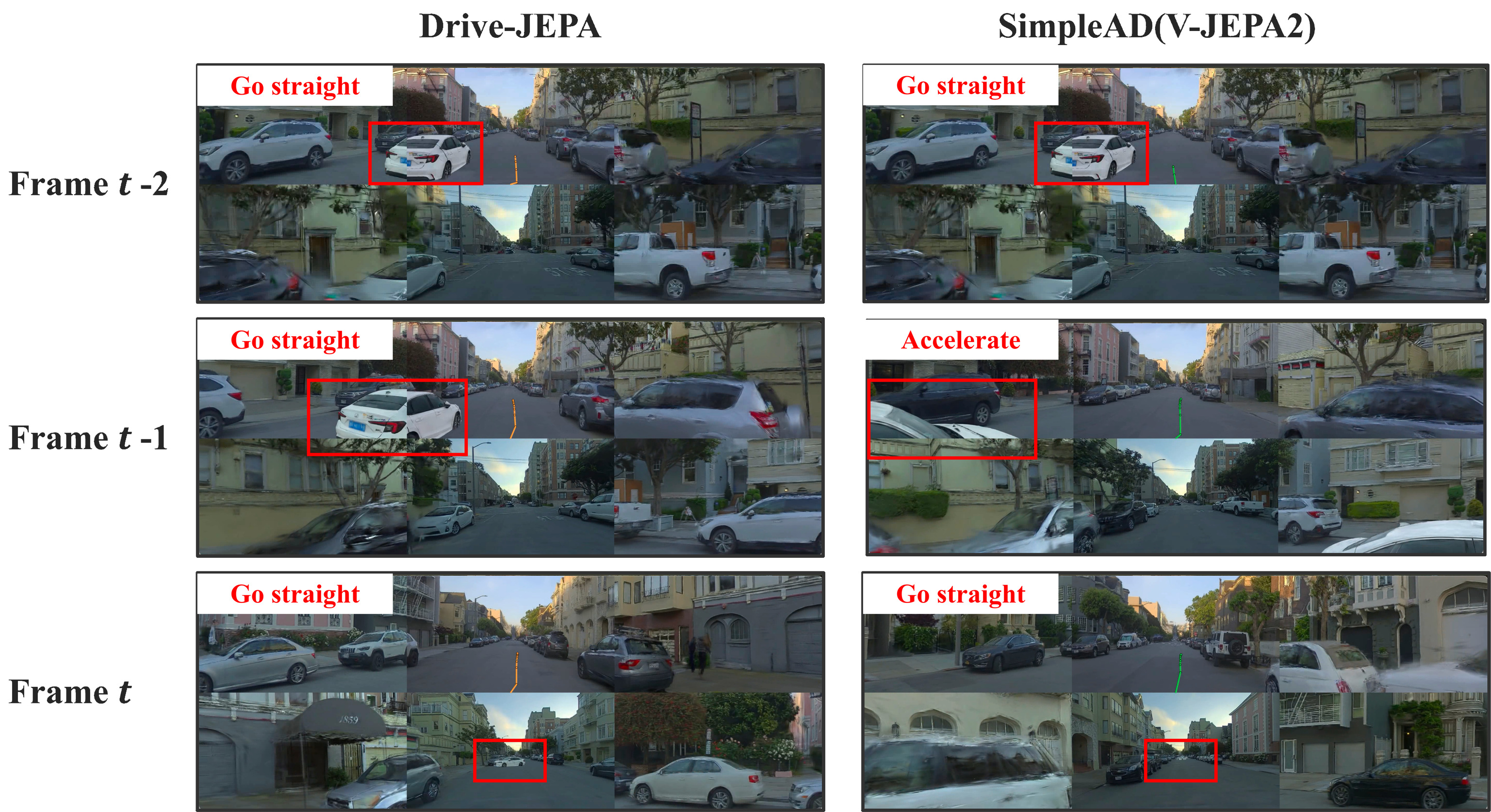}
  \par\vspace{0.5em}(II) Comparison with same-direction traffic.
\end{figure*}

\begin{figure*}[t!]
  \centering
  \includegraphics[width=0.99\textwidth]{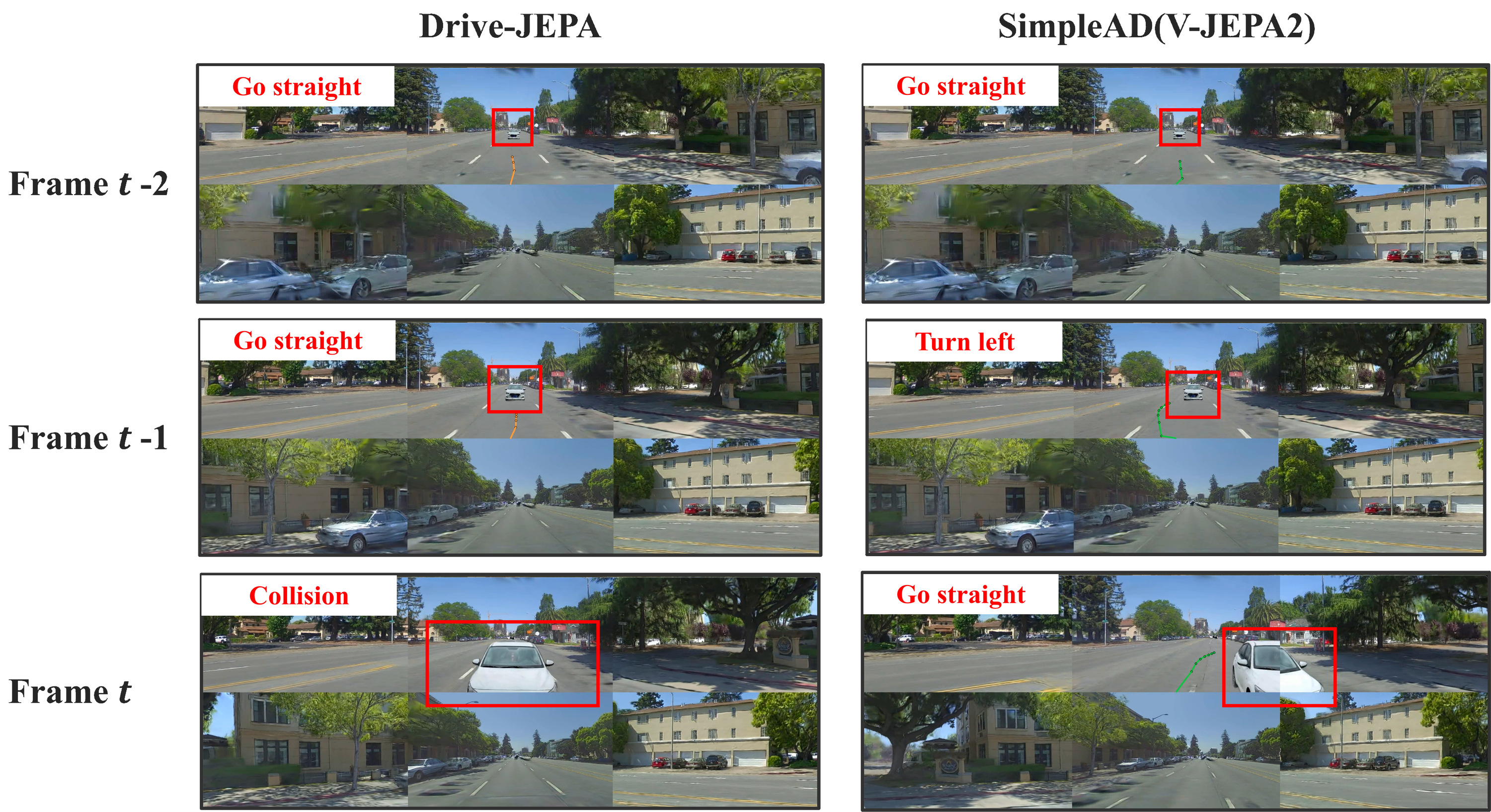}
  \par\vspace{0.5em}(III) Comparison under oncoming traffic.
\end{figure*}

\end{document}